\documentclass[a4paper,conference]{IEEEtran}
\IEEEoverridecommandlockouts

\usepackage{cite}
\usepackage{amsmath,amssymb,amsfonts}
\usepackage{dsfont}
\usepackage{graphicx}
\usepackage{tikz}
\usepackage{tikzscale}
\usepackage{standalone}
\usepackage{pgfplots}
\pgfplotsset{compat=1.18}
\usepgfplotslibrary{groupplots}
\usetikzlibrary{
    matrix,
    arrows.meta,
    shapes.symbols,
    positioning,
    calc,
    patterns
}
\newcommand{\datapath}{figures/plots/data}
\usepackage{booktabs}
\usepackage{array}
\usepackage{tabularx}
\usepackage{makecell}
\usepackage[table]{xcolor}
\usepackage{pgfplotstable}
\usepackage{nicematrix}
\usepackage{stfloats}
\usepackage{placeins}
\usepackage{textcomp}
\usepackage{verbatim}
\usepackage{balance}
\usepackage{url}
\usepackage{fancyhdr}
\usepackage{algorithmic}
\usepackage{subcaption}
\newcommand{\authorfont}{\fontsize{11pt}{10pt}\selectfont}
\renewcommand\IEEEkeywordsname{Keywords}

\begin{document}

\title{Constrained Multi-Agent Reinforcement Learning for Airborne Separation Assurance in Free Flight}

\author{\IEEEauthorblockN{\authorfont Arsyi Aziz, Alex Zongo, Peng Wei}
\IEEEauthorblockA{\normalsize The George Washington University \\
\normalsize Washington, DC, USA}
\and
\IEEEauthorblockN{\authorfont Jan Groot}
\IEEEauthorblockA{\normalsize Delft University of Technology \\
\normalsize Delft, The Netherlands}
}

\maketitle

\begin{abstract}
Free flight can support more flexible and efficient aircraft trajectories, but requires aircraft to maintain safe separation in dense and dynamic airborne traffic. This paper investigates whether multi-agent reinforcement learning (MARL) can learn such behavior across diverse multi-aircraft encounters. To this end, we develop an end-to-end constrained MARL framework for three-dimensional decentralized autonomous flight. We formulate separation assurance as a constrained Markov decision process (CMDP) with soft constraints and train the policy using PPO-Lagrangian. A cross-attention network parameterizes the policy to generate heading, speed, and altitude advisories in a continuous action space. To promote generalization, training scenarios were randomized across traffic patterns, aircraft initial conditions, and conflict geometries. The learned policies were evaluated both within the training distribution and on a separate suite of 84 evaluation episodes. Across these environments, the conflict-constrained policies achieved high flight-completion rates and relatively low conflict rates. On the evaluation suite, these policies achieved lower conflict rates and lower or comparable loss-of-separation rates than the geometric Modified Voltage Potential (MVP) method. However, MVP maintained greater separation during loss-of-separation events, with shallower incursions. These results indicate that MARL can learn effective free-flight behavior, although further improvement in separation robustness is necessary before safety-critical deployment.
\end{abstract}



\section{Introduction} \label{sec:introduction}
Air traffic control has traditionally relied on predefined airways, sector boundaries, and altitude layers to organize traffic and maintain safe separation. Although this structure enhances predictability, its routing and altitude constraints can limit airspace efficiency as traffic demand increases \cite{reynolds2014air, liu2021causal}. These limitations have motivated more flexible approaches to airspace management. Trajectory-Based Operations (TBO) organizes traffic around planned trajectories \cite{faatbo}, while Free Route Airspace (FRA) \cite{eurocontrolfra} and Free Flight \cite{hoekstra2002freeflight} offer greater freedom in route selection and execution.

Operating within this more flexible airspace requires resolving conflicts while maintaining flight-plan adherence. In the autonomous setting considered here, aircraft follow direct, waypoint-based flight plans with prescribed speed and altitude targets. Multi-agent reinforcement learning (MARL) offers a way to learn conflict-resolution advisories that accommodate these objectives through interaction with simulated traffic \cite{groot2024bluesky}. However, existing approaches often omit explicit flight-plan constraints \cite{razzaghi2024survey}, leaving open how aircraft can learn to maintain separation while adhering to their flight plans.

Addressing this gap requires first distinguishing task performance from safety. For instance, an aircraft may be tasked with reaching its next waypoint while adhering to prescribed speed and altitude targets, whereas maintaining minimum separation from other aircraft may define the safety requirement. In RL, however, the aggregation of such factors into a single reward function may allow improvements in task performance to outweigh separation penalties~\cite{achiam2017constrained}. Unsafe behavior may therefore yield higher returns, which is undesirable.

An additional challenge to adoption is whether learned separation strategies remain effective beyond the training scenarios. This is particularly relevant in free flight, where aircraft may encounter traffic configurations that differ from those seen during training. Furthermore, Deep RL policies are known to overfit to their training environments so strong training metrics alone do not establish reliable performance.

These considerations regarding safety and generalizability therefore motivate our research question:
\begin{quote}
\textit{Can constrained MARL enable aircraft to autonomously maintain safe separation in unfamiliar free-flight encounters?}
\end{quote}

To address this question, we formulate autonomous airborne separation assurance as a constrained Markov decision process (CMDP) and solve it
with PPO-Lagrangian. We note at the outset that this formulation enforces separation only \emph{in expectation}; the Lagrangian relaxation turns the
constraints into adaptively weighted penalties rather than as a hard pernalty. We therefore study what constrained learning alone can achieve, as a policy layer that may be complemented by execution-time safety mechanisms in deployment. The contributions of this paper are:
\begin{itemize}
  \item A decentralized CMDP formulation of free-flight separation assurance in which flight-plan adherence (track, altitude, speed, smoothness) is the reward and safety is encoded as a set of constrained cost functions;
  \item A three-dimensional continuous action space comprising waypoint-relative heading, speed, and altitude residuals, in which the zero action recovers nominal flight-plan guidance across heterogeneous OpenAP aircraft types;
  \item A cross-attention transformer policy with von~Mises and scaled Beta heads that respect the angular and bounded action domains;
  \item An evaluation on a deterministic suite of 84 encounter scenarios outside the training distribution, against MVP~\cite{hoekstra2002freeflight} as a baseline.
\end{itemize}
Compared with our earlier work~\cite{aziz2025transformer}, which learned discrete speed advisories  with safety encoded as
reward penalties, this paper (i) separates safety from the reward through explicit CMDP constraints, (ii) extends the action space to continuous
heading, speed and altitude adjustments relative to the flight plan, and
(iii) evaluates out-of-distribution encounters against a geometric separation assurance baseline method.

The remainder of the paper is organized as follows. Section~\ref{sec:related-work} reviews related work on conflict resolution, multi-agent reinforcement learning, and constrained reinforcement learning. Section~\ref{sec:problem-formulation} presents the CMDP formulation, followed by the learning architecture and training methodology in Section~\ref{sec:methodology}. Section~\ref{sec:results} presents the evaluation results, and Section~\ref{sec:discussions} discusses their implications. Finally, Section~\ref{sec:conclusion} concludes the paper.

\section{Related Work} \label{sec:related-work}
\subsection{Geometric and Optimization-Based Conflict Resolution}
State-based and geometric conflict detection and resolution methods use relative aircraft states, encounter geometry, or velocity-space constraints to generate tactical separation maneuvers. Representative approaches include Modified Voltage Potential (MVP) \cite{hoekstra2002freeflight} and velocity-obstacle formulations such as VO \cite{fiorini1998motion} and ORCA \cite{van2011reciprocal}. These methods are particularly attractive for decentralized conflict resolution because they can derive maneuvers directly from local traffic states and encounter geometry. State-based methods such as MVP have also demonstrated effective performance in high-density traffic under macroscopic safety, efficiency, and stability metrics \cite{hoekstra2021statebased}. By design, these methods are tactical in nature, focusing on immediate conflict resolution rather than longer-term efficiency, with performance depending on hand-tuned parameters such as look-ahead time and separation buffers.

Optimization-based methods provide a complementary approach by formulating conflict resolution as a constrained trajectory-planning problem. Mixed-integer programming \cite{pallottino2002conflict} and optimal-control methods \cite{raghunathan2004dynamic} can explicitly incorporate separation constraints, aircraft dynamics, and trajectory objectives. However, their computational cost grows with the number of interacting aircraft and planning horizon, which can hinder real-time operation in dense traffic \cite{pelegrin2022aircraft}.

\subsection{MARL in Air Traffic Management}

Multi-Agent Reinforcement Learning (MARL) provides a framework for learning conflict-resolution policies directly from complex interactions among multiple aircraft. Under the centralized training and decentralized execution (CTDE) paradigm, methods such as MADDPG and MAPPO learn coordinated policies during training while allowing individual agents to act independently based on local observations at execution time \cite{lowe2017multi, yu2022surprising}. This decentralized execution paradigm has been applied to separation assurance in dynamic airspace, leading to decentralized MARL (Dec-MARL) approaches for multi-aircraft conflict resolution \cite{groot2023using, aziz2025transformer, dalmau2020air}.

A key limitation of standard Dec-MARL formulations is that safety requirements are often incorporated into the reward function alongside competing task objectives. Although reward shaping can encourage safer behavior, it does not distinguish the safety signal from the task-performance signal during optimization. This motivates constrained reinforcement-learning formulations, in which task performance is represented through the reward while safety requirements are specified separately as constraints \cite{achiam2017constrained, 2026sameer}.

\subsection{Constrained Reinforcement Learning and CMDPs}
The constrained Markov decision process (CMDP) formulation separates performance from safety by maximizing expected return subject to expected cost constraints \cite{achiam2017constrained}. Approaches such as Lagrangian primal-dual methods \cite{liu2021policy} and Constrained Policy Optimization \cite{achiam2017constrained} incorporate these constraints explicitly into the policy optimization process. However, these constraints are satisfied only in expectation, implying that violations may still occur.

To provide hard guarantees, learned policies can be complemented by execution-time mechanisms, such as runtime safety filters and control barrier functions, which prevent unsafe actions before they are executed \cite{ames2017control, zongo2026runtime}. While effective at enforcing safety, such filters may become restrictive or induce abrupt maneuvers in dense multi-aircraft encounters.

Pang et al.~\cite{pang2026maf} combine both approaches in the work closest to ours. They formulate multi-aircraft trajectory planning around thunderstorm cells as a constrained decentralized MDP, solved with independent DDPG and a Lagrangian objective, and add a pre-trained multi-head action-filter network that masks unsafe actions. Their setting is two-dimensional, with heading changes at a fixed flight level.

Our formulation differs from these works in two respects. First, it relies on soft CMDP constraints alone, without an action filter or safety terms in the reward, which isolates the separation performance attainable through constrained learning. Second, it targets free flight, in which aircraft resolve conflicts while following their flight plans; it therefore acts in three dimensions, with continuous heading, speed and altitude adjustments relative to the planned trajectory.

\section{Problem Formulation} \label{sec:problem-formulation}
We formulate separation assurance in free flight operations as a constrained multi-agent Markov decision-making problem. Each aircraft seeks to satisfy the constraints associated with its active route waypoint, including position, speed, and altitude targets, while maintaining safe separation from surrounding traffic. The active waypoint defines nominal altitude, track angle, and speed targets, from which the policy may temporarily deviate when necessary to resolve conflicts. Waypoint-following performance is encouraged through the reward function, while separation requirements are expressed through constrained cost functions. These constraints are incorporated into the optimization via Lagrangian relaxation, as described later in Section~\ref{sec:ppo-lag}.

All aircraft execute a shared decentralized policy $\pi_\theta$, under which each aircraft $i$ selects an action at time $t$ based on a local observation $o_i^t$:
\begin{equation*}
a_i^t \sim \pi_\theta(\cdot \mid o_i^t).
\end{equation*}The resulting policy optimization problem is formulated as a constrained Markov decision process (CMDP):
\begin{equation*}
\max_{\theta}
\mathbb{E}_{\pi_\theta}
\left[
\sum_{t=0}^{\infty} \gamma^t r_i^t
\right]
\quad
\text{s.t.}
\quad
\mathbb{E}_{\pi_\theta}
\left[
\sum_{t=0}^{\infty} \gamma^t \mathbf{c}_i^t
\right]
\leq
\mathbf{d},
\end{equation*}where $r_i^t$ denotes the route-following reward, $\mathbf{c}_i^t$ is the safety-cost vector, $\mathbf{d}$ specifies the corresponding constraint limits, and $\gamma \in [0,1)$ is the discount factor. Because all aircraft execute the shared policy simultaneously, the expectation is taken over the joint trajectory distribution induced by $\pi_\theta$.

\subsection{Dynamics Model}
Aircraft dynamics are treated as unknown during policy optimization. We therefore use BlueSky Sandbox,\footnote{\url{https://github.com/ArsyiAziz/bluesky-sandbox}} our multi-agent interface to BlueSky \cite{hoekstra2016bluesky}, with OpenAP providing the underlying dynamics \cite{sun2020openap}. Training spans the fixed-wing aircraft types available in OpenAP, covering a range of commercial and business aircraft with different performance characteristics. The simulator uses a $0.05\ \mathrm{s}$ timestep, with safety incursions evaluated at the same temporal resolution.

\subsection{Observation Space}
\begin{figure}[tbp]
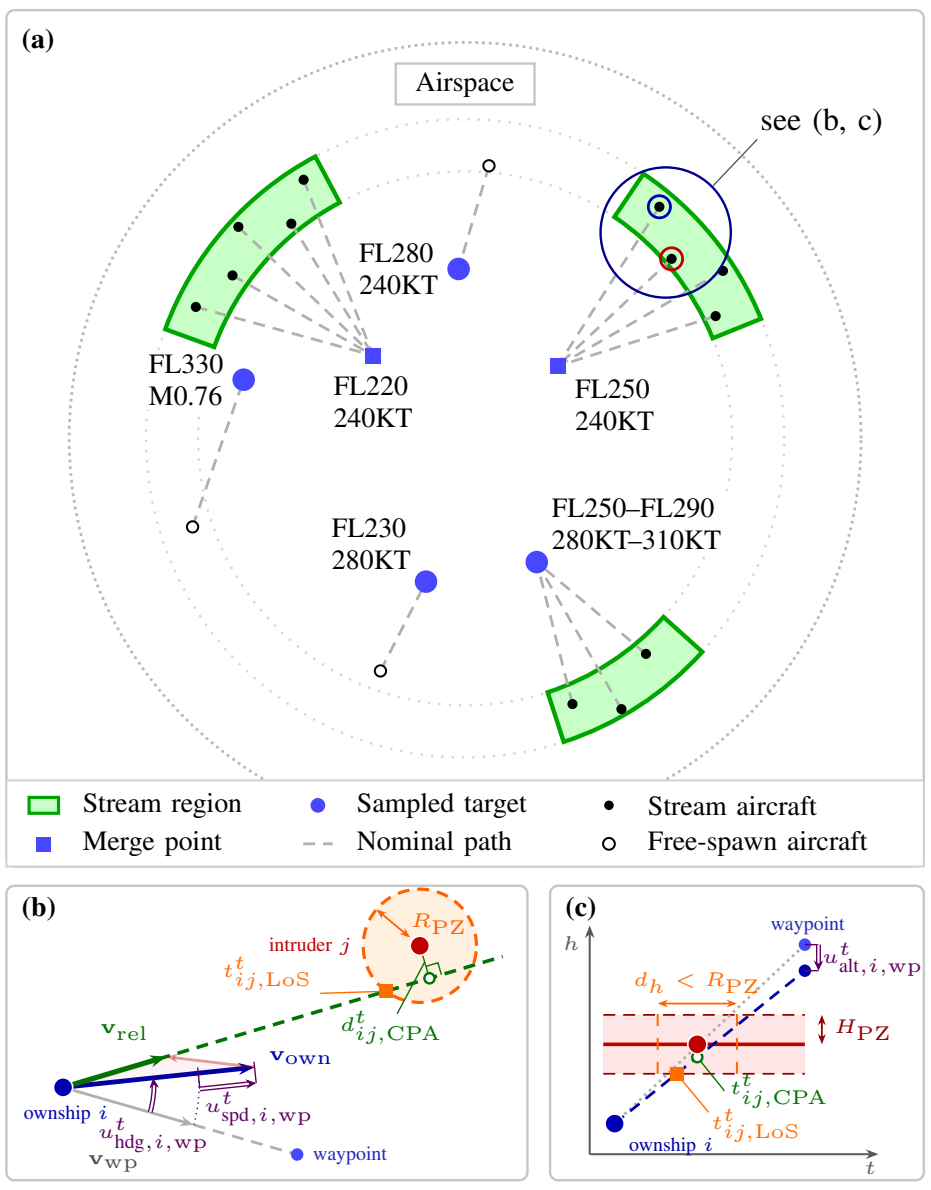

\centering
\includestandalone[width=0.7\columnwidth]{figures/sector}
\begingroup
\hyphenpenalty=10000
\exhyphenpenalty=10000
\sloppy
\caption[Simulation environment and encounter geometry.]{%
\setlength{\lineskip}{2pt}%
\setlength{\lineskiplimit}{2pt}%
\textbf{Simulation environment and encounter encoding.}
\textbf{(a)} Airspace
structure of the training environment. Each episode initializes up to three green spawn streams with randomized sizes and locations. Aircraft are assigned target waypoints with aircraft-specific speed and altitude requirements.  \textbf{(b, c)} Horizontal and vertical views of the circled encounter, showing constant-velocity extrapolation, loss-of-separation time $t^t_{ij,\mathrm{LoS}}$, closest-approach distance $d^t_{ij,\mathrm{CPA}}$, and waypoint-relative actions. The protected zone has radius $R_{\mathrm{PZ}}=5\,\mathrm{NM}$ and half-height $H_{\mathrm{PZ}}=1{,}000\,\mathrm{ft}$; $d_h<R_{\mathrm{PZ}}$ indicates horizontal entry. Superscript $t$ denotes time; $i$ and $j$ denote ownship and intruder.
\par
}
\label{fig:training_environment}
\endgroup
\end{figure}
Each agent observes its ownship state and a relative representation of nearby intruders (Table~\ref{tab:observation-space}).
After temporal stacking and before encoding, these representations contain 33 ownship components and 34 components per intruder. In each representation, five scalar quantities are stacked over four observations sampled at 5~s intervals.

Ownship features describe aircraft state, waypoint and autopilot errors, and performance limits. Intruder features describe relative
position and velocity in the ownship track frame, aircraft performance, and conflict geometry predicted under constant-velocity
extrapolation. Conflict features include time to loss of separation (tLoS), time to closest point of approach (tCPA), relative position
and horizontal and vertical separation at CPA, and signed vertical separation at conflict entry
(see Fig.~\ref{fig:training_environment}(b) and (c)). Ownship observations also include estimated time to the active waypoint and time to reach its target altitude.

During centralized training, the critic additionally receives five privileged inputs per intruder describing route intent, to include waypoint track error, waypoint distance, and waypoint altitude and speed errors. These inputs are withheld from the actor during both training and execution, reflecting deployment settings in which intruder route intent may be unavailable because of operational constraints
or proprietary considerations.

\begin{table*}[t]
\centering
\caption{Observation Space}
\label{tab:observation-space}

\begin{minipage}[t]{0.49\textwidth}
\vspace{0pt}
\begin{tabularx}{\linewidth}{@{}X l c c c@{}}
\toprule
Feature & Encoding & Count & Frames & Total \\
\midrule
\multicolumn{5}{@{}l}{\textit{Ownship: actor and critic}} \\
\cmidrule(lr){1-5}
Altitude
  & Min-max & 1 & 1 & 1 \\
Waypoint track error
  & $(\cos,\sin)$ & 1 & 4 & 4 \\
Waypoint distance
  & Min-max & 1 & 1 & 1 \\
Waypoint altitude error
  & Symmetric & 1 & 1 & 1 \\
Calibrated airspeed
  & Min-max & 1 & 4 & 4 \\
Waypoint speed error
  & Symmetric & 1 & 1 & 1 \\
AP heading error
  & $(\cos,\sin)$ & 1 & 1 & 1 \\
AP altitude error
  & Symmetric & 1 & 1 & 1 \\
AP airspeed error
  & Symmetric & 1 & 1 & 1 \\
Vertical speed
  & Symmetric & 1 & 4 & 4 \\
Performance envelope
  & Min-max & 6 & 1 & 6 \\
Estimated time to waypoint
  & Min-max & 1 & 4 & 4 \\
Time to waypoint altitude
  & Min-max & 1 & 4 & 4 \\
\midrule
\multicolumn{2}{r}{Ownship total}
  & \textbf{18} & -- & \textbf{33} \\
\bottomrule
\end{tabularx}
\end{minipage}
\hfill
\begin{minipage}[t]{0.49\textwidth}
\vspace{0pt}
\begin{tabularx}{\linewidth}{@{}X l c c c@{}}
\toprule
Feature & Encoding & Count & Frames & Total \\
\midrule
\multicolumn{5}{@{}l}{\textit{Per intruder: actor and critic}} \\
\cmidrule(lr){1-5}
Relative position
  & Symmetric & 2 & 1 & 2 \\
Relative altitude
  & Symmetric & 1 & 1 & 1 \\
Relative velocity
  & Symmetric & 2 & 4 & 8 \\
Relative vertical speed
  & Symmetric & 1 & 4 & 4 \\
Time to separation loss$^\dagger$
  & Min-max & 1 & 4 & 4 \\
Time to CPA
  & Min-max & 1 & 4 & 4 \\
Relative position at CPA
  & Symmetric & 2 & 1 & 2 \\
Horizontal CPA separation$^\dagger$
  & Min-max & 1 & 1 & 1 \\
Vertical CPA separation$^\dagger$
  & Min-max & 1 & 1 & 1 \\
Signed vertical entry separation$^\dagger$
  & Symmetric & 1 & 1 & 1 \\
Performance envelope
  & Min-max & 6 & 1 & 6 \\
\midrule
\multicolumn{2}{r}{Per-intruder total}
  & \textbf{19} & -- & \textbf{34} \\
\midrule
\multicolumn{5}{@{}l}{\textit{Per intruder: critic only}} \\
\cmidrule(lr){1-5}
Waypoint track error
  & $(\cos,\sin)$ & 1 & 1 & 1 \\
Waypoint distance
  & Min-max & 1 & 1 & 1 \\
Waypoint altitude error
  & Symmetric & 1 & 1 & 1 \\
Waypoint speed error
  & Symmetric & 1 & 1 & 1 \\
\midrule
\multicolumn{2}{r}{Critic-only total}
  & \textbf{4} & -- & \textbf{4} \\
\bottomrule
\end{tabularx}
\end{minipage}

\par\vspace{3pt}
\begin{minipage}{\textwidth}
\raggedright

\par\smallskip
\textit{Encoding:}
Min-max maps to $[0,1]$, symmetric maps to $[-1,1]$, clipped to feasible ranges.
Angular features are mapped as cosine and sine pairs.

\par\smallskip
\textit{Definitions:}
AP = autopilot; CPA = closest point of approach.
AP errors are relative to the corresponding autopilot setpoints.
Waypoint errors are relative to the active waypoint targets.
Privileged waypoint features refer to each intruder's own waypoint.
Relative position and velocity contain along-track and cross-track
components in the ownship track frame.
The performance envelope contains minimum and maximum speed,
maximum climb and descent rates, ceiling, and maximum takeoff weight.

\par\smallskip
\textit{Ranges:}
Track and heading errors: $\pm180^\circ$;
waypoint distance: $[0,260]$~NM;
relative position: $[-60,60]$~NM;
relative altitude and signed vertical entry separation:
$[-2000,2000]$~ft;
relative velocity: $[-600,600]$~kt;
relative position at CPA: $[-15,15]$~NM;
horizontal CPA separation: $[0,8]$~NM;
vertical CPA separation: $[0,2000]$~ft.
Other fields use their default bounds.

\par\smallskip
$^\dagger$Computed using an 8~NM / 2000~ft conflict-detection
zone, compared with the 5~NM / 1000~ft protected zone used for the cost calculation.

\end{minipage}

\end{table*}

\subsection{Action Space}
Each agent performs actions every $5 \ \text{s}$ based on waypoint-relative adjustments to altitude, heading, and speed:
\begin{equation*}
\mathbf{u}_i^t =
\left[
u_{\text{alt},i,\mathrm{wp}}^t,\;
u_{\text{hdg},i,\mathrm{wp}}^t,\;
u_{\text{spd},i,\mathrm{wp}}^t
\right]^\top.
\end{equation*}
The action components offset the nominal guidance of the active route waypoint. The altitude and speed adjustments span the feasible range defined by the aircraft's performance limits, while the heading adjustment spans the full $360^\circ$ angular domain. For instance, a negative altitude adjustment commands flight below the nominal altitude, a negative heading adjustment commands a left turn relative to the nominal route direction, and a positive speed adjustment commands flight faster than the nominal speed (see Fig.~\ref{fig:training_environment}(b) and (c)).

Unlike the direct heading, speed, or altitude commands used in prior RL formulations \cite{razzaghi2024survey}, waypoint-relative residuals make zero action correspond to nominal waypoint guidance. This allows the policy to learn separation assurance adjustments relative to the planned trajectory. When those adjustments are no longer needed, the policy can restore nominal guidance by returning the residuals to zero.

\subsection{Reward Specification}

The reward function encourages waypoint completion, adherence to the nominal flight plan, and smooth aircraft motion. At each timestep, the reward is defined as
\begin{equation*}
r_i^t = b_i^t - \mathbf{w}^\top\boldsymbol{\ell}_i^t,
\end{equation*}
where $b_i^t$ is the terminal bonus for waypoint completion and
\begin{equation*}
\boldsymbol{\ell}_i^t =
[\ell_{i,\mathrm{trk}}^t,\ell_{i,\mathrm{alt}}^t,\ell_{i,\mathrm{spd}}^t,\ell_{i,\mathrm{jit}}^t]^\top
\end{equation*}
collects four normalized penalties. The track, altitude, and speed terms penalize deviations from the desired track angle and the waypoint's target altitude and speed, respectively. The jitter term penalizes abrupt changes in realized track, vertical speed, and calibrated airspeed. All four penalties are weighted equally, with $\mathbf{w}=\mathbf{1}_4$. Safety is handled separately through explicit cost constraints.

\subsection{Safety Specifications}
Two types of safety costs are considered in the problem formulation. The first is the loss-of-separation (LoS) cost, which captures violations of the prescribed minimum separation requirements between aircraft. In this work, the minimum separation thresholds are set to the standard separation minima of $5\ \textrm{NM}$ horizontally and $1{,}000\ \textrm{ft}$ vertically. The total LoS cost is therefore defined as
\begin{equation*}
c_{\mathrm{los},i}
=
\sum_{i \neq j}
\mathds{1}_{
\left\{
s^{\mathrm{hor}}_{ij} < 5\,\textrm{NM}
\;\land\;
s^{\mathrm{ver}}_{ij} < {1{,}000}\,\textrm{ft}
\right\}},
\end{equation*}
where $s^{\mathrm{hor}}_{ij}$ and $s^{\mathrm{ver}}_{ij}$ denote the horizontal and vertical separation distances, respectively, between aircraft $i$ and $j$. Thus, $c_{\mathrm{los}}$ counts aircraft pairs that simultaneously violate the horizontal and vertical separation requirements.

The second safety cost accounts for predicted conflicts. For each aircraft $i$, a conflict is defined as a predicted loss of separation occurring within the standard $300\,\textrm{s}$ look-ahead horizon~\cite{hoekstra2002freeflight}. The conflict cost for aircraft $i$ is defined as
\begin{equation*}
c_{\mathrm{conf},i}
=
\sum_{i\neq j}
\mathds{1}_{\left\{
\tau^{\mathrm{conf}}_{ij} \leq 300\,\mathrm{s}\right\}}
\, p_{ij},
\end{equation*}
where $\tau^{\mathrm{conf}}_{ij}$ denotes the predicted time at which aircraft $i$ and $j$ enter the protected-zone conflict region, and $p_{ij}\in[0,1]$ denotes the normalized protected-zone penetration severity. The penetration severity is defined as the minimum of the normalized horizontal and vertical penetration depths for the aircraft pair. Consequently, the conflict cost accounts for the predicted breach of LoS within the look-ahead horizon.

When both safety measures are enforced as hard constraints, the corresponding loss-of-separation and conflict thresholds can be set to zero, yielding $d_{\mathrm{los}} \leq 0$ and $d_{\mathrm{conf}} \leq 0$. Because both cost terms are nonnegative, these conditions are equivalent to $d_{\mathrm{los}} = 0$ and $d_{\mathrm{conf}} = 0$. The first condition prevents an actual loss of separation, whereas the second imposes a proactive safety requirement by excluding trajectories predicted to cause a loss of separation. The constraints therefore maintain separation while anticipating and preventing future conflicts before they materialize.

\section{Methodology} \label{sec:methodology}
\subsection{PPO-Lagrangian}\label{sec:ppo-lag}

To solve the CMDP defined in Section~\ref{sec:problem-formulation}, we employ PPO Lagrangian (PPO-Lag), which is an extension of PPO~\cite{schulman2017proximal} that incorporates safety constraints through a Lagrangian relaxation~\cite{ray2019benchmarking}. The corresponding Lagrangian is given by
\begin{equation*}
\mathcal{L}(\theta,\boldsymbol{\lambda})
=
J_R(\pi_\theta)
-
\boldsymbol{\lambda}^{\top}
\left(
\mathbf{J}_C(\pi_\theta)-\mathbf{d}
\right),
\end{equation*}
where $J_R(\pi_\theta)$ is the expected discounted reward return, $\mathbf{J}_C(\pi_\theta)$ is the vector of expected discounted cost returns, $\mathbf{d}$ is the vector of constraint thresholds, and $\boldsymbol{\lambda}\geq \mathbf{0}$ is the vector of Lagrange multipliers (dual variables).

The Lagrange multipliers act as dynamic weights on the safety penalties. After each policy update, the multipliers are adjusted according to the observed constraint violation:
\begin{equation*}
\boldsymbol{\lambda}
\leftarrow
\left[
\boldsymbol{\lambda}
+
\eta_{\lambda}
\left(
\mathbf{J}_C(\pi_\theta)-\mathbf{d}
\right)
\right]_+,
\end{equation*}
where $\eta_{\lambda}$ is the multiplier learning rate and $[\cdot]_+$ denotes projection onto the nonnegative orthant. In this work, the safety thresholds are set to zero, $\mathbf{d}=\mathbf{0}$, corresponding to zero tolerance for safety cost, and the multipliers are bounded to a maximum value of 100. Since the LoS and conflict costs are nonnegative, any observed safety violation increases the corresponding multiplier, while zero cost leaves it unchanged. Therefore, the safety penalty weights are non-decreasing during training.

For each policy update, PPO discourages large policy changes through a clipped surrogate objective. This objective uses the Lagrangian-penalized advantage estimate $A_t^{\mathcal{L}}=A_t^R-\boldsymbol{\lambda}^{\top}\mathbf{A}_t^C$, where $A_t^R$ and $\mathbf{A}_t^C$ denote reward and safety-cost advantage estimates, respectively. Policy and multiplier updates follow an approximate primal–dual procedure for
\begin{equation*}
\max_{\theta}\min_{\boldsymbol{\lambda}\geq\mathbf{0}}
\mathcal{L}(\theta,\boldsymbol{\lambda}).
\end{equation*}
Further optimization details are given in \cite{schulman2017proximal, ray2019benchmarking}, with the hyperparameters summarized in Table~\ref{tab:hyperparameters}.

\begin{table}[t]
    \centering
    \caption{Hyperparameters employed in this study}
\begin{tabular}{ll}
\toprule
Hyperparameter & Value \\
\midrule
\multicolumn{2}{l}{\textit{PPO}} \\
Total environment steps & $5\times10^{6}$ \\
Parallel environments & 8 \\
Rollout length (per environment) & 1024 \\
Update epochs & 4 \\
Minibatches per epoch & 32 \\
Discount $\gamma$ & 0.99 \\
GAE $\lambda$ & 0.95 \\
Clip ratio $\epsilon$ & 0.2 \\
Entropy coefficient & 0 \\
Value loss coefficient & 0.5 \\
Max.\ gradient norm & 0.5 \\
Optimizer & Adam \\
Learning rate (actor / critic) & $3\times10^{-4}$ / $1\times10^{-3}$ \\
Advantage normalization & reward and cost \\
Value normalization & PopArt~\cite{hessel2019multi} ($\beta = 0.95$) \\
\midrule
\multicolumn{2}{l}{\textit{Lagrangian}} \\
Cost limit $d$ & 0 \\
Cost discount / GAE $\lambda$ & 0.99 / 0.95 \\
Multiplier optimizer & SGD \\
Multiplier learning rate & 0.035 \\
Initial / max.\ multiplier & 0.1 / 100 \\
Constraints & LoS (L), conflict (C), both (L+C) \\
\midrule
\multicolumn{2}{l}{\textit{Architecture}} \\
Intruder encoder & cross-attention pooling \\
Attention layers / heads & 2 / 4 \\
Embedding dim.\ (actor / critic) & 64 / 84 \\
MLP hidden layers & (256, 256) \\
Policy distribution & Beta; von Mises (heading) \\
Critic & centralized, separate cost encoder \\
\midrule
\multicolumn{2}{l}{\textit{Environment}} \\
Decision interval / simulation step & 5 s / 0.05 s \\
Episode time limit & 3600 s \\
Reward weights$^\dagger$ & 1 / 1 / 1 / 1 \\
Terminal reward & 1 \\
Waypoint capture$^\ddagger$ & 3 NM / 1000 ft / 10 kt \\
\bottomrule
\multicolumn{2}{l}{\footnotesize $^\dagger$Track / altitude / speed / jitter. $^\ddagger$Radius / altitude / speed.} \\
\end{tabular}

    \label{tab:hyperparameters}
\end{table}


\subsection{Model Architecture}

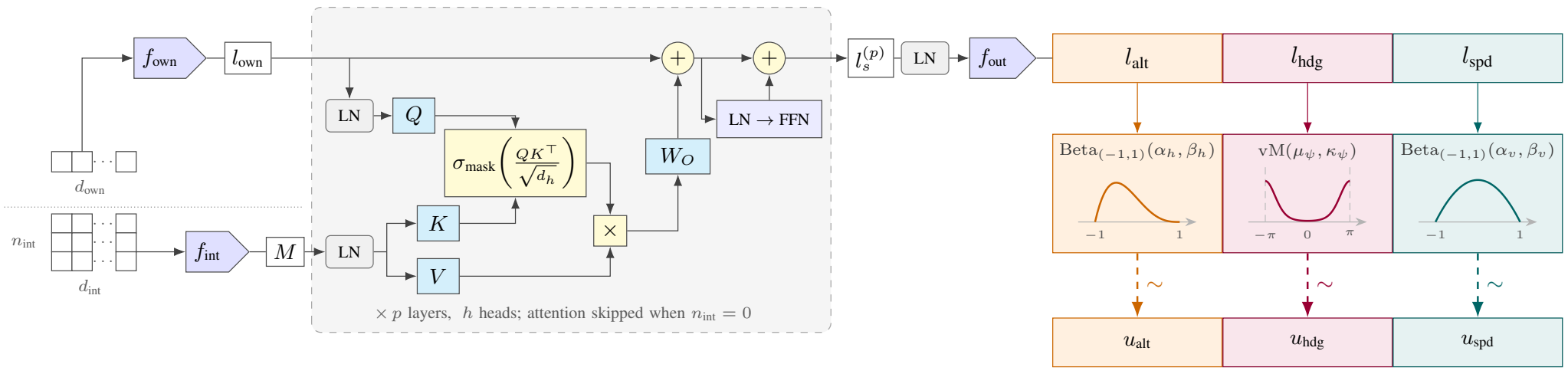
\begin{figure*}[htbp]
\centering
\def\colw{2.5cm}
\begin{tikzpicture}[
  encstyle/.style={draw=black!70, fill=blue!12, font=\small},
  attstyle/.style={draw=black!70, fill=cyan!15, font=\small,
                   minimum width=0.62cm, minimum height=0.52cm},
  normstyle/.style={draw=black!55, fill=black!6, font=\scriptsize,
                    minimum width=0.70cm, minimum height=0.48cm, rounded corners=2pt},
  opstyle/.style={draw=black!70, fill=yellow!20, font=\small},
  plusstyle/.style={draw=black!70, fill=yellow!20, font=\small, circle, inner sep=1.4pt},
  statestyle/.style={draw=black!70, fill=white, font=\small, inner sep=3pt},
  ffnstyle/.style={draw=black!70, fill=blue!8, font=\scriptsize,
                   minimum width=1.55cm, minimum height=0.55cm},
  altcolor/.style={draw=orange!80!black, fill=orange!12},
  hdgcolor/.style={draw=purple!70!black, fill=purple!10},
  spdcolor/.style={draw=teal!70!black,   fill=teal!10},
  distcard/.style={minimum width=\colw, minimum height=1.75cm},
  actionnode/.style={font=\small, minimum width=\colw, minimum height=0.72cm},
  flow/.style={arrows=-Latex, draw=black!75},
  note/.style={font=\scriptsize, text=black!65}
]
\def\ymain{5.0}
\draw[fill=white, draw=black!70] (-0.40,3.62) rectangle (-0.10,3.32);
\draw[fill=white, draw=black!70] (-0.10,3.62) rectangle ( 0.20,3.32);
\draw[fill=white, draw=black!70] ( 0.55,3.62) rectangle ( 0.85,3.32);
\node[note, scale=0.9] at (0.38,3.47) {$\dots$};
\node[note] at (0.17,3.1) {$d_{\text{own}}$};
\foreach \y in {2.42, 2.14, 1.86} {
  \draw[fill=white, draw=black!70] (-0.40,\y) rectangle (-0.10,\y+0.28);
  \draw[fill=white, draw=black!70] (-0.10,\y) rectangle ( 0.20,\y+0.28);
  \draw[fill=white, draw=black!70] ( 0.55,\y) rectangle ( 0.85,\y+0.28);
}
\node[note, scale=0.9] at (0.38,2.56) {$\dots$};
\node[note, scale=0.9] at (0.38,2.28) {$\dots$};
\node[note, scale=0.9] at (0.38,2) {$\dots$};
\node[note] at (-0.81,2.27) {$n_{\text{int}}$};
\node[note, minimum width=14pt] at ( 0.17,1.62) {$d_{\text{int}}$};
\draw[densely dotted, black!45] (-1.10,2.80) -- (3.30,2.80);
\node[encstyle, shape=signal, minimum height=17pt] (fown) at (1.20,\ymain) {$f_{\text{own}}$};
\node[encstyle, shape=signal, minimum height=17pt] (fint) at (1.90,2.14) {$f_{\text{int}}$};
\node[statestyle] (lown) at (2.50,\ymain) {$l_{\text{own}}$};
\node[statestyle] (mem)  at (3.05,2.14) {$M$};
\draw[flow] (0.05,3.62) -- (0.05,\ymain) -- (fown.west);
\draw[flow, -] (fown.east) -- (lown.west);
\draw[flow] (0.85,2.14) -- (fint.west);
\draw[flow, -] (fint.east) -- (mem.west);
\draw[fill=black!4, draw=black!35, dashed, rounded corners=4pt]
      (3.44,0.95) rectangle (11.11,5.75);
\node[note, align=center] at (7.15,1.22)
      {$\times\,p$ layers,\; $h$ heads; attention skipped  when $n_{\text{int}}=0$};
\node[normstyle] (lnq)  at (4.00,4.15) {LN};
\node[normstyle] (lnkv) at (4.00,2.14) {LN};
\node[attstyle] (Q) at (4.95,4.15) {$Q$};
\node[attstyle] (K) at (5.31,2.56) {$K$};
\node[attstyle] (V) at (5.31,1.78) {$V$};
\node[opstyle] (sm)  at (6.45,3.45)
      {$\sigma_{\text{mask}}\!\left(\tfrac{QK^{\top}}{\sqrt{d_h}}\right)$};
\node[opstyle] (mul) at (7.85,2.45) {$\times$};
\node[attstyle, minimum width=0.95cm] (WO) at (8.85,3.55) {$W_{O}$};
\node[plusstyle] (plus1) at (8.85,\ymain) {$+$};
\node[ffnstyle]  (ffn)   at (10.20,4.10) {LN\;$\to$\;FFN};
\node[plusstyle] (plus2) at (10.20,\ymain) {$+$};
\draw[flow] (4.00,\ymain) -- (lnq.north);
\draw[flow] (lnq.east) -- (Q.west);
\draw[flow] (Q.east) -| (sm.north);
\draw[flow] (mem.east) -- (lnkv.west);
\draw[flow, -] (lnkv.east) -- (4.55,2.14) coordinate (kvsplit);
\draw[flow] (kvsplit) |- (K.west);
\draw[flow] (kvsplit) |- (V.west);
\draw[flow] (K.east) -| (sm.south);
\draw[flow] (V.east) -| (mul.south);
\draw[flow] (sm.east) -| (mul.north);
\draw[flow] (mul.east) -| (WO.south);
\draw[flow] (WO.north) -- (plus1.south);
\draw[flow] (lown.east) -- (plus1.west);
\draw[flow] (plus1.east) -- (plus2.west);
\draw[flow] (9.2,5) -- (9.2,4.1) -- (ffn.west);
\draw[flow] (ffn.north) -- (plus2.south);
\node[statestyle] (lp)  at (11.70,\ymain) {$l_{s}^{(p)}$};
\node[normstyle]  (lnf) at (12.50,\ymain) {LN};
\node[encstyle, shape=signal, minimum height=17pt] (fout) at (13.50,\ymain) {$f_{\text{out}}$};
\draw[flow] (plus2.east) -- (lp.west);
\draw[flow, -] (lp.east) -- (lnf.west);
\draw[flow] (lnf.east) -- (fout.west);
\matrix (m) [
  matrix of math nodes,
  nodes={minimum height=0.72cm, minimum width=\colw, inner sep=0pt, anchor=center},
  row sep=0, column sep=0
] at (18.15,\ymain) {
  |[altcolor]| l_{\text{alt}} & |[hdgcolor]| l_{\text{hdg}} & |[spdcolor]| l_{\text{spd}} \\
};
\draw[flow, -] (fout.east) -- (m-1-1.west);
\node[distcard, altcolor, below=0.75cm of m-1-1] (card1) {};
\draw[flow, orange!80!black] (m-1-1.south) -- (card1.north);
\begin{scope}[shift={(card1.center)}, xscale=1.25]
  \draw[black!30, -Stealth] (-0.70,-0.42) -- (0.70,-0.42);
  \draw[thick, orange!80!black, domain=-0.5:0.5, samples=40]
        plot (\x, {-0.42 + 5.5*(\x+0.5)*(0.5-\x)^3});
  \node[font=\scriptsize, text=black!80] at (0,0.62) {$\mathrm{Beta}_{(-1,1)}(\alpha_h,\beta_h)$};
  \node[font=\tiny, text=black!70, anchor=north] at (-0.5,-0.42) {$-1$};
  \node[font=\tiny, text=black!70, anchor=north] at ( 0.5,-0.42) {$1$};
\end{scope}
\node[distcard, hdgcolor, below=0.75cm of m-1-2] (card2) {};
\draw[flow, purple!80!black] (m-1-2.south) -- (card2.north);
\begin{scope}[shift={(card2.center)}, xscale=1.25]
\draw[black!30, -Stealth] (-0.70,-0.42) -- (0.70,-0.42);
\draw[densely dashed, black!25] (-0.5,-0.42) -- (-0.5,0.42);
\draw[densely dashed, black!25] ( 0.5,-0.42) -- ( 0.5,0.42);
\draw[thick, purple!80!black, domain=-0.5:0.5, samples=80]
plot (\x, {-0.42 + 0.10*exp(1.8*cos(\x*360 - 180))});
\node[font=\scriptsize, text=black!80] at (0,0.62)
{$\mathrm{vM}(\mu_\psi,\kappa_\psi)$};
\node[font=\tiny, text=black!70, anchor=north] at (-0.5,-0.42) {$-\pi$};
\node[font=\tiny, text=black!70, anchor=north] at ( 0.0,-0.42) {$0$};
\node[font=\tiny, text=black!70, anchor=north] at ( 0.5,-0.42) {$\pi$};
\end{scope}
\node[distcard, spdcolor, below=0.75cm of m-1-3] (card3) {};
\draw[flow, teal!80!black] (m-1-3.south) -- (card3.north);
\begin{scope}[shift={(card3.center)}, xscale=1.25]
  \draw[black!30, -Stealth] (-0.70,-0.42) -- (0.70,-0.42);
  \draw[thick, teal!80!black, domain=-0.5:0.5, samples=40]
        plot (\x, {-0.42 + 0.62*(1 - 4*\x*\x)});
  \node[font=\scriptsize, text=black!80] at (0,0.62) {$\mathrm{Beta}_{(-1,1)}(\alpha_v,\beta_v)$};
  \node[font=\tiny, text=black!70, anchor=north] at (-0.5,-0.42) {$-1$};
  \node[font=\tiny, text=black!70, anchor=north] at ( 0.5,-0.42) {$1$};
\end{scope}
\node[actionnode, altcolor, below=0.95cm of card1] (act1) {$u_{\text{alt}}$};
\node[actionnode, hdgcolor, below=0.95cm of card2] (act2) {$u_{\text{hdg}}$};
\node[actionnode, spdcolor, below=0.95cm of card3] (act3) {$u_{\text{spd}}$};
\draw[arrows=-Latex, dashed, thick, orange!80!black] (card1.south) -- (act1.north)
      node[midway, right, font=\small] {$\sim$};
\draw[arrows=-Latex, dashed, thick, purple!80!black] (card2.south) -- (act2.north)
      node[midway, right, font=\small] {$\sim$};
\draw[arrows=-Latex, dashed, thick, teal!80!black] (card3.south) -- (act3.north)
      node[midway, right, font=\small] {$\sim$};
\end{tikzpicture}
\caption{\textbf{Policy network architecture.} Ownship and intruder tokens are processed
through cross-attention layers to parameterize the action distributions from
which control actions are sampled.}
\label{fig:network_architecture}
\end{figure*}

The policy used in the updates is parameterized by the cross-attention network visualized in Fig.~\ref{fig:network_architecture}. It combines the ownship observation with those of nearby intruders to generate separation-assurance advisories. Separate embedding layers preserve the distinct roles of ownship and surrounding traffic while projecting both into a common token space for attention.

The transformer consists of $p=2$ layers. In each layer, the embedded ownship token is updated via cross-attention with $h=4$ attention heads over the intruder tokens. This allows the policy to selectively incorporate information from traffic relevant to the current encounter. After $p$ cross-attention layers, the resulting ownship embedding jointly encodes the route-following objective and the surrounding traffic context. This representation is then passed to separate output heads that parameterize the three action components.
\subsection{Policy Distribution Parameterization}
The three output heads define a factorized conditional distribution over the waypoint-relative action components,
\begin{equation*}
\pi_\theta(\mathbf{u}_i^t\mid o_i^t)
=\prod_{a\in\{\mathrm{alt},\mathrm{hdg},\mathrm{spd}\}}
\pi_\theta^a(u_{a,i}^t\mid o_i^t).
\end{equation*}

The choice of distribution for each action component is guided by the geometry and physical constraints of the corresponding control variable. The heading adjustment is an angular quantity and is therefore modeled using a \mbox{von Mises distribution},
\begin{equation*}
u_{\text{hdg,}i,\mathrm{wp}}^t
\sim
\mathrm{VonMises}(\mu_\psi,\kappa_\psi).
\end{equation*}
Its circular support respects angular periodicity without a wrap-around discontinuity. The parameters $\mu_\psi$ and $\kappa_\psi$ specify the preferred track adjustment and concentration, respectively.

Altitude and speed adjustments, by contrast, are non-periodic but constrained by finite operational limits. To encode these bounds in the policy, both are modeled using scaled Beta distributions over the normalized action interval,
\begin{equation*}
u_{\text{alt},i,\mathrm{wp}}^t\!\sim\!\mathrm{Beta}_{(-1,1)}(\alpha_h,\beta_h),\;
u_{\text{spd},i,\mathrm{wp}}^t\!\sim\!\mathrm{Beta}_{(-1,1)}(\alpha_v,\beta_v).
\end{equation*}
Here, $\mathrm{Beta}_{(-1,1)}$ is a standard Beta distribution affinely transformed from $(0,1)$ to $(-1,1)$, ensuring bounded samples. Its shape is controlled by $\alpha$ and $\beta$. Sampled action log-probabilities are used in the PPO-Lagrangian update.

\subsection{Training Scenario}

To expose this policy to varied encounters, each training episode samples up to three converging streams of aircraft around a circular airspace, varying stream sizes, locations, aircraft positions, and spawn times. Additional aircraft may spawn anywhere in the sector. Training spans 5 million timesteps across eight parallel environments, with up to 48 aircraft \mbox{per episode}.

Spawns are accepted only when initially conflict-free, ensuring that conflicts arise from aircraft motion. Each aircraft receives speed and altitude targets and a waypoint selected as either a merge point or a random sector location.

Waypoint targets are constrained by the feasible speed and altitude envelope of each OpenAP aircraft type. A minimum altitude of $1{,}000\ \textrm{ft}$ is imposed, and each flight is limited to $3{,}600\ \textrm{s}$ (1~hour).

\section{Experimental Results} \label{sec:results}
This section evaluates the proposed framework in terms of safety and navigation performance across a range of multi-aircraft traffic scenarios. We consider three learned policy variants: PPO-Lag (C), trained using the Conflict-Only cost channel; PPO-Lag (L), trained using the LoS cost channel; and PPO-Lag (L+C), trained using both LoS and Conflict cost channels. We first examined their performance on the training distribution and subsequently evaluate their generalization to a deterministic set of conflict scenarios. The learned policies were compared against the Modified Voltage Potential (MVP) conflict-resolution method \cite{hoekstra2002freeflight} using horizontal resolution (H) and combined horizontal and vertical resolution (H+V). No-action and random-action policies were additionally included as simple reference baselines.

\subsection{Evaluation Scenarios and Metrics}
\begin{figure*}[htbp]
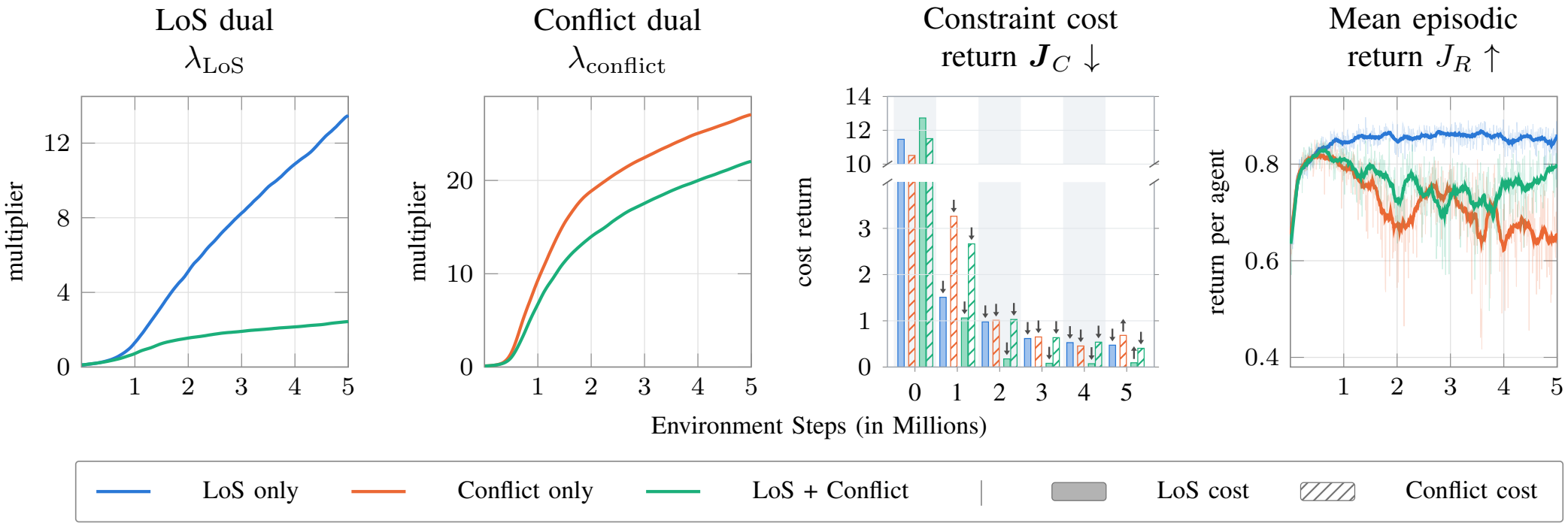

\centering
\includestandalone[width=0.8\textwidth]{figures/plots/lagrangian_curves}
\caption{\textbf{Training curves for the PPO-Lag models.} Thick lines indicate the mean across stochastic samples, while the
shaded regions span the minimum and maximum values. Arrows above the cost bars
show the change from the previous milestone ($\downarrow$~decrease,
$\uparrow$~increase, $\rightarrow$~unchanged).}
\label{fig:lagrange-curves}
\end{figure*}

The learned policies were evaluated using deterministic action selection across 84 evaluation cases spanning a range of traffic geometries. These included pairwise encounters, crossing and merging traffic, multi-aircraft convergence, and scenarios without intruder aircraft. In contrast to the randomized traffic configurations encountered during training, the deterministic evaluation set allows the behavior of the policies to be examined under specific and repeatable settings.

Performance was evaluated using both safety and navigation metrics. Safety was characterized by LoS and conflict rates, together with the minimum and median separation distances observed during LoS events. Smaller separation distances indicate deeper incursions into the protected zone. Navigation performance was measured by episode-level success rate and reward return, using the waypoint-tracking and smoothness terms defined in Section~\ref{sec:problem-formulation}.

Qualitative comparisons of the resulting trajectories are provided in the accompanying videos.\footnote{Training results: \url{https://youtu.be/B9Awi2db4wk}.}
\footnote{Evaluation results: \url{https://youtu.be/4inO7M5aF9E}.}

\subsection{Training Performance}

Figure~\ref{fig:lagrange-curves} shows the evolution of the reward returns, cost returns, and corresponding dual variables during training. The mean cost returns decreased most rapidly early in training and declined more gradually thereafter, indicating a progressive reduction in constraint violations. The corresponding dual variables increased throughout training and, as described in Sec.~\ref{sec:methodology}, are non-decreasing by construction.

The episodic reward remained relatively stable for PPO-Lag (L), whereas the models incorporating the conflict constraint exhibited lower rewards and greater variability. This effect was most pronounced for PPO-Lag (C), while PPO-Lag (L+C) generally retained higher episodic reward toward the end of training. Overall, all three models reduced constraint violations while maintaining task completion.

\subsection{Evaluation Performance}

\begin{table*}[htbp]
\centering
\caption{Benchmark of the learned and baseline policies in the training and evaluation environments.}
\label{tab:benchmark}
\setlength{\tabcolsep}{4pt}
\small
\setlength{\tabcolsep}{5pt}
\begin{tabular}{l|ccccccccc}
\toprule
Algorithm & \makecell{LoS\\rate $\downarrow$} & \makecell{Conflict\\time $\downarrow$} & \makecell{Success\\rate $\uparrow$} & \makecell{Return\\per\\aircraft $\uparrow$} & \makecell{Min.\ sep.\\(NM) $\uparrow$} & \makecell{Median sep.\\(NM) $\uparrow$} & \makecell{Extra dist.\\(NM) $\downarrow$} & \makecell{Extra time\\(s) $\to\!0$} & \makecell{Alt.\ dev.\\(ft) $\downarrow$} \\
\midrule
\multicolumn{10}{l}{\textit{Training environment (100 episodes)}} \\
\midrule
PPO-Lag (L) & \cellcolor{orange!25}0.210 & \cellcolor{orange!25}0.176 & \cellcolor{green!25}\textbf{0.998} & \cellcolor{green!25}\textbf{0.880} & \cellcolor{orange!25}0.078 & \cellcolor{orange!25}3.850 & \cellcolor{yellow!25}2.9 & \cellcolor{orange!25}$-$83 & \cellcolor{orange!25}321 \\
PPO-Lag (C) & \cellcolor{yellow!25}\underline{0.110} & \cellcolor{green!25}\textbf{0.035} & \cellcolor{green!25}\textbf{0.998} & \cellcolor{orange!25}0.794 & \cellcolor{yellow!25}\underline{3.018} & \cellcolor{yellow!25}4.355 & \cellcolor{orange!25}5.4 & \cellcolor{green!25}\textbf{16} & \cellcolor{yellow!25}319 \\
PPO-Lag (L+C) & \cellcolor{yellow!25}0.180 & \cellcolor{yellow!25}\underline{0.039} & \cellcolor{green!25}\textbf{0.998} & \cellcolor{yellow!25}0.826 & \cellcolor{yellow!25}0.453 & \cellcolor{yellow!25}4.215 & \cellcolor{yellow!25}5.2 & \cellcolor{yellow!25}\underline{$-$22} & \cellcolor{yellow!25}\underline{302} \\
MVP (H) & \cellcolor{yellow!25}0.170 & \cellcolor{yellow!25}0.042 & \cellcolor{yellow!25}\underline{0.989} & \cellcolor{yellow!25}\underline{0.868} & \cellcolor{yellow!25}2.155 & \cellcolor{yellow!25}\underline{4.895} & \cellcolor{green!25}\textbf{2.6} & \cellcolor{yellow!25}34 & \cellcolor{green!25}\textbf{0} \\
MVP (H+V) & \cellcolor{green!25}\textbf{0.100} & \cellcolor{green!25}\textbf{0.035} & \cellcolor{orange!25}0.985 & \cellcolor{yellow!25}0.852 & \cellcolor{green!25}\textbf{3.239} & \cellcolor{green!25}\textbf{4.998} & \cellcolor{yellow!25}\underline{2.7} & \cellcolor{yellow!25}39 & \cellcolor{green!25}\textbf{0} \\
\cmidrule(lr){1-10}
Do nothing & 0.790 & 0.249 & 0.995 & 0.923 & 0.010 & 1.172 & 2.1 & 21 & 0 \\
Random & 0.700 & 0.197 & 0.018 & $-$3.079 & 0.058 & 1.684 & 24.8 & 329 & 445 \\
\midrule
\multicolumn{10}{l}{\textit{Evaluation environments (84 episodes)}} \\
\midrule
PPO-Lag (L) & \cellcolor{orange!25}0.476 & \cellcolor{orange!25}0.338 & \cellcolor{green!25}\textbf{0.985} & \cellcolor{green!25}\textbf{0.862} & \cellcolor{orange!25}0.076 & \cellcolor{orange!25}1.069 & \cellcolor{green!25}\textbf{0.5} & \cellcolor{green!25}\textbf{4} & \cellcolor{yellow!25}230 \\
PPO-Lag (C) & \cellcolor{green!25}\textbf{0.179} & \cellcolor{yellow!25}\underline{0.060} & \cellcolor{yellow!25}\underline{0.966} & \cellcolor{yellow!25}0.647 & \cellcolor{yellow!25}1.162 & \cellcolor{yellow!25}3.826 & \cellcolor{orange!25}5.3 & \cellcolor{yellow!25}36 & \cellcolor{yellow!25}\underline{206} \\
PPO-Lag (L+C) & \cellcolor{yellow!25}\underline{0.238} & \cellcolor{green!25}\textbf{0.050} & \cellcolor{yellow!25}0.965 & \cellcolor{yellow!25}\underline{0.655} & \cellcolor{yellow!25}0.136 & \cellcolor{yellow!25}3.699 & \cellcolor{yellow!25}4.8 & \cellcolor{yellow!25}\underline{35} & \cellcolor{orange!25}270 \\
MVP (H) & \cellcolor{yellow!25}\underline{0.238} & \cellcolor{yellow!25}0.084 & \cellcolor{orange!25}0.882 & \cellcolor{orange!25}0.210 & \cellcolor{green!25}\textbf{4.998} & \cellcolor{green!25}\textbf{4.999} & \cellcolor{yellow!25}\underline{0.6} & \cellcolor{orange!25}138 & \cellcolor{green!25}\textbf{0} \\
MVP (H+V) & \cellcolor{yellow!25}0.321 & \cellcolor{yellow!25}0.063 & \cellcolor{yellow!25}0.889 & \cellcolor{yellow!25}0.243 & \cellcolor{yellow!25}\underline{3.424} & \cellcolor{yellow!25}\underline{4.998} & \cellcolor{yellow!25}0.8 & \cellcolor{orange!25}138 & \cellcolor{green!25}\textbf{0} \\
\cmidrule(lr){1-10}
Do nothing & 0.798 & 0.589 & 1.000 & 0.998 & 0.001 & 0.120 & 0.0 & 0 & 0 \\
Random & 0.750 & 0.105 & 0.075 & $-$5.190 & 0.025 & 1.099 & 1.6 & 22 & 376 \\
\bottomrule
\end{tabular}

\vspace{2pt}
\begin{minipage}{\textwidth}
\footnotesize
Learned-policy actions are selected using the mean of each policy distribution.
Colors rank the learned policies and MVP variants within each column
(\colorbox{green!25}{best}, \colorbox{yellow!25}{intermediate},
\colorbox{orange!25}{worst}); \textbf{bold} and \underline{underline}
additionally mark the best and second-best. Tied values share a rank, while
trivial baselines are excluded.

\textit{Note:} PPO-Lag (L), PPO-Lag (C), and PPO-Lag (L+C) denote the LoS,
conflict, and combined constraint channels, respectively. MVP (H) denotes
horizontal resolution, and MVP (H+V) denotes combined horizontal and vertical
resolution. Separations are taken over infringing episodes only. Extra
distance, extra time, and altitude deviation are medians over aircraft that
reached their goals, with the latter two restricted to goals carrying a
speed or altitude constraint.
\end{minipage}

\end{table*}

Table~\ref{tab:benchmark} compares the trained PPO-Lag policies with the MVP baselines in both the training and deterministic evaluation environments. On the training distribution, all PPO-Lag variants maintained near-complete task success while achieving low constraint violation rates. PPO-Lag (C) and PPO-Lag (L+C), in particular, achieved conflict rates comparable to MVP while preserving higher success rates. MVP (H+V) provided stronger LoS separation, however, as indicated by the LoS and separation-distance metrics.

Route deviations were generally larger in the training environment, partly because the initial speeds, headings, and altitudes were randomized across the full operating envelope. Under these conditions, turn-radius constraints can force an aircraft to deviate from the direct path to a nearby waypoint, for example by initially turning away before approaching it. This effect is evident in the do-nothing baseline, which incurred an additional 2.1~NM of travel and 21~s of flight time during training, compared with no additional distance or time during evaluation.

In deterministic evaluation, PPO-Lag (L), (C), and (L+C) achieved success rates of 98.5\%, 96.6\%, and 96.5\%, with episodic LoS rates of 47.6\%, 17.9\%, and 23.8\%, respectively. MVP (H) and (H+V) achieved 88.2\% and 88.9\% success, with LoS rates of 23.8\% and 32.1\%, respectively. Both conflict-constrained policies retained strong conflict-avoidance performance and higher reward returns than MVP, with PPO-Lag (C) achieving the lowest LoS rate and PPO-Lag (L+C) the lowest conflict rate. However, MVP maintained greater separation during LoS events, with separation distances remaining closer to the protected-zone boundary. The learned policies sometimes produced substantially deeper incursions. These results indicate that improved conflict-avoidance performance alone does not fully capture the severity of separation violations.

The efficiency metrics further show that the two approaches resolve conflicts differently. The learned conflict-constrained policies remained closer to schedule than MVP, with 35--36~s of extra time compared with 138~s, but flew longer routes, with 4.8--5.3~NM of extra distance compared with 0.6--0.8~NM. Their final altitudes also differed from the prescribed targets by 206--270~ft. MVP, in contrast, restored the target altitude exactly because the autopilot resumes the planned altitude once a conflict is resolved. In evaluation, PPO-Lag (L) showed the smallest deviations from the nominal route and schedule, with 0.5~NM of extra distance and 4~s of extra time, consistent with its higher return but also its higher LoS rate.

\subsection{Scenario-Level Performance}

\begin{table*}
    \caption{LoS breach rates for all evaluation scenarios.}
    \label{tab:scenario-analysis-all}
\definecolor{losLo}{HTML}{FBE4DD}
\definecolor{losMd}{HTML}{F4BEB1}
\definecolor{losHi}{HTML}{E79281}

\newcommand{\nb}{\textcolor{black!40}{0.00}}          
\newcommand{\rt}[2]{
  \ifdim #1pt=0pt \nb
  \else
    \ifdim #1pt<0.35pt \cellcolor{losLo}%
    \else\ifdim #1pt<0.70pt \cellcolor{losMd}%
    \else \cellcolor{losHi}%
    \fi\fi
    #1\,\textcolor{black!55}{\scriptsize(#2)}%
  \fi}
\newcommand{\grp}[1]{\itshape #1}
\newcommand{\keybox}[2]{\colorbox{#1}{\vphantom{Ag}#2}}

\resizebox{\textwidth}{!}{%
\NiceMatrixOptions{custom-line = {letter = I, tikz = {black, dashed}}}
\begin{NiceTabular}{@{}l|cccccIl|ccccc@{}}
\toprule
\Block[l]{2-1}{Scenario} & \Block{1-3}{PPO-Lag} & & & \Block{1-2}{MVP} &
& \Block[l]{2-1}{Scenario} & \Block{1-3}{PPO-Lag} & & & \Block{1-2}{MVP} & \\
\cmidrule(lr){2-4}\cmidrule(lr){5-6}\cmidrule(lr){8-10}\cmidrule(lr){11-12}
& L & C & L+C & H & H+V & & L & C & L+C & H & H+V \\
\midrule
\Block[l]{1-6}{\grp{Pairwise encounters}} &     &     &     &     &                  & \Block[l]{1-6}{\grp{Convergent and concurrent coordination}} &                  &                  &                  &                  & \\
Head-on (1)                               & \nb & \nb & \nb & \nb & \nb              & Ring (7)                                                     & \rt{0.86}{1.464} & \nb              & \nb              & \rt{0.14}{4.999} & \rt{0.29}{4.999} \\
Crossing (1)                              & \nb & \nb & \nb & \nb & \nb              & Superconflict (7)                                            & \rt{1.00}{2.329} & \rt{0.43}{4.497} & \rt{0.57}{3.518} & \rt{0.86}{4.999} & \rt{1.00}{4.998} \\
Overtaking (1)                            & \nb & \nb & \nb & \nb & \rt{1.00}{4.999} & Goal convergence (7)                                         & \rt{1.00}{0.461} & \rt{0.14}{3.826} & \rt{0.86}{4.298} & \rt{0.71}{4.998} & \rt{1.00}{4.998} \\
Speed conflict (1)                        & \nb & \nb & \nb & \nb & \nb              & Merging (6)                                                  & \rt{1.00}{0.532} & \rt{0.67}{4.059} & \rt{0.83}{3.700} & \rt{0.67}{4.999} & \rt{0.67}{4.998} \\
Shallow crossing (3)                      & \nb & \nb & \nb & \nb & \nb              & Diverging (6)                                                & \rt{1.00}{0.473} & \rt{1.00}{4.046} & \rt{0.50}{3.012} & \rt{0.33}{4.999} & \rt{0.17}{3.424} \\
Climb through (1)                         & \nb & \nb & \nb & \nb & \nb              & Asymmetric (6)                                               & \rt{0.67}{3.068} & \nb              & \nb              & \nb              & \nb \\
Descend through (1)                       & \nb & \nb & \nb & \nb & \nb              & Multi-point (3)                                              & \rt{0.33}{2.731} & \nb              & \nb              & \nb              & \nb \\
Squeeze (1)                               & \nb & \nb & \nb & \nb & \nb              & Mixed multi (3)                                              & \rt{0.33}{4.780} & \nb              & \nb              & \nb              & \rt{0.33}{4.999} \\
\midrule
\Block[l]{1-6}{\grp{Structured flows}} &                  &                  &                  &                  &                  & \Block[l]{1-6}{\grp{Conflict-free controls}} &     &     &     &     & \\
Parallel same (6)                      & \nb              & \nb              & \nb              & \nb              & \nb              & Solo (1)                                     & \nb & \nb & \nb & \nb & \nb \\
Parallel opposite (6)                  & \nb              & \nb              & \nb              & \nb              & \nb              & Solo two-leg (1)                             & \nb & \nb & \nb & \nb & \nb \\
Streams (7)                            & \rt{0.14}{4.817} & \nb              & \nb              & \rt{0.29}{4.999} & \rt{0.57}{4.998} & Solo climb (1)                               & \nb & \nb & \nb & \nb & \nb \\
Staggered (6)                          & \rt{0.17}{2.940} & \rt{0.17}{2.928} & \rt{0.33}{3.411} & \nb              & \nb              &                                              &     &     &     &     & \\
Blocked vertical (1)                   & \nb              & \nb              & \nb              & \nb              & \nb              &                                              &     &     &     &     & \\
\bottomrule

\end{NiceTabular}

}

\begin{minipage}{\textwidth}\footnotesize
\vspace{2pt}

The number following each scenario name indicates the number of episodes. Parentheses within cells report the minimum separation (NM) among breaching episodes. Cell shading denotes LoS breach rate: \colorbox{losLo}{$<0.35$}, \colorbox{losMd}{$0.35$--$0.69$}, and \colorbox{losHi}{$\geq 0.70$}.

\textit{Note:} PPO-Lag (L), (C), and (L+C) denote
    the LoS, conflict, and combined constraint channels, respectively.
    MVP (H) denotes horizontal resolution and MVP (H+V) horizontal and
    vertical resolution. 
\end{minipage}
\end{table*}

To identify which encounters drive these aggregate differences, Table~\ref{tab:scenario-analysis-all} separates LoS breach rates by geometry. The accompanying minimum separation values distinguish frequent marginal breaches from deeper incursions.

The scenario-level results show that performance depends strongly on the geometry of the encounter. Simple crossing and parallel-opposite encounters are resolved without LoS violations by all three learned policies. More complex through-traffic configurations, such as ring and streams, are also successfully resolved by a couple of the constraint formulations, with both PPO-Lag (C) and PPO-Lag (L+C) producing no LoS violations in these cases. In contrast, scenarios requiring coordinated responses from several aircraft remain challenging for all three learned policies, particularly merging, superconflict, and diverging encounters. However, PPO-Lag (C) avoids LoS in most goal-convergence cases.

\section{Discussion} \label{sec:discussions}
The results in Table~\ref{tab:benchmark} demonstrate effective decentralized coordination across several encounter types. Conflict-constrained PPO-Lag policies achieved lower conflict rates than MVP while maintaining higher success rates. PPO-Lag (C) also achieved a lower episodic LoS rate than either MVP variant (H or H+V), and PPO-Lag (L+C) matched MVP (H), although these differences corresponded to only a few episodes out of 84.

These aggregate rates, however, do not capture violation severity. Both learned policies produced deeper protected-zone incursions, whereas almost all MVP violations were marginal, with separation distances of 4.998--4.999~NM. This gap is consistent with a formulation that penalizes expected safety cost during optimization without filtering unsafe advisories at execution time. Because approximate optimization of these soft constraints does not provide hard separation guarantees in unseen encounters, execution-time safety mechanisms could complement the learned policies before deployment.

The two approaches also differed in how they resolved conflicts. The learned policies largely preserved arrival times at the cost of longer routes and residual altitude offsets, whereas MVP preserved the route and altitude but incurred larger delays, consistent with its reliance on velocity adjustments. Because reward return favors minimal intervention, it does not by itself indicate better flight-plan adherence.

Among the learned policies, separation performance also depended on the choice of cost signal. Conflict-constrained policies generally outperformed the LoS-only policy, plausibly because predicted conflicts provide denser and more anticipatory feedback before separation is lost. LoS events, in contrast, become less frequent as safety improves, leaving fewer informative samples for learning the cost value function.

One might therefore expect that combining both signals would further improve safety, but the results show that this was not consistently the case. Relative to the LoS-only policy, the combined formulation reduced both conflict and LoS rates. Relative to the conflict-only policy, however, it achieved a slightly lower conflict rate and higher return, but resulted in more frequent LoS events and more severe worst-case violations. Adding the LoS constraint therefore did not provide a consistent improvement over the conflict-only formulation. Further hyperparameter tuning could potentially improve this trade-off, although this remains to be investigated. More broadly, these findings warrant exploring different PPO-Lag hyperparameter settings and conflict-prediction look-ahead times to identify configurations that further improve the balance between safety and return.

Finally, performance depended on encounter geometry, with recurring LoS breaches in merging and diverging encounters across all three learned policies. This suggests that the separation strategies learned through randomized training did not generalize equally across encounter types. Deterministic evaluation therefore complements randomized testing by identifying encounter geometries in which separation remained unreliable despite favorable aggregate performance.

\section{Conclusion} \label{sec:conclusion}
This work formulated aircraft separation assurance in free flight as a CMDP and trained a cross-attention policy to generate decentralized separation advisories in continuous three-dimensional airspace. The policy was trained on randomized traffic with the objective of reaching the next waypoint while adhering to prescribed speed and altitude targets. It was then evaluated in deterministic encounters against horizontal-only and combined horizontal-vertical MVP baselines.

The evaluations demonstrated the potential of constrained MARL to support separation assurance while maintaining high task-completion rates and arrival times close to schedule. Although the conflict-constrained policies compared favorably with MVP across several metrics, they flew longer routes and arrived with residual altitude offsets, and residual LoS events sometimes involved deeper protected-zone incursions. These violations highlight the distinction between constraining expected safety cost and enforcing minimum separation at every time step. Reliable separation during coordinated multi-aircraft encounters therefore remains a challenge, motivating the enforcement of hard separation constraints before safety-critical deployment.

To strengthen separation robustness, future work could expand training exposure to rare safety-critical events and to the encounter geometries that remained challenging, such as merging and diverging traffic, while improving coordination among aircraft. Balancing multiple safety constraints, for example through per-constraint multiplier tuning, could also allow the LoS and conflict costs to be combined more effectively. Alongside these training improvements, execution-time safety mechanisms such as runtime safety filters could complement the CMDP's expected-cost constraints by modifying unsafe advisories before they are executed, enforcing hard separation constraints under specified operating assumptions.

\section*{Acknowledgment}
Arsyi Aziz and Peng Wei gratefully acknowledge support from the National Science Foundation (NSF) under Grant \mbox{No. 2312092}.


\bibliographystyle{IEEEtran}
\bibliography{refs}

\end{document}